\documentclass[letterpaper]{article} 

\usepackage[preprint]{aaai2027}  

\usepackage{tikz}
\usetikzlibrary{arrows.meta,calc}

\definecolor{tmInk}{HTML}{172033}
\definecolor{tmMuted}{HTML}{667085}
\definecolor{tmLine}{HTML}{CBD5E1}
\definecolor{tmGrid}{HTML}{D7DEE8}

\definecolor{tmBlue}{HTML}{3157A4}
\definecolor{tmBlueSoft}{HTML}{E9EFFB}

\definecolor{tmKey}{HTML}{0F766E}
\definecolor{tmKeySoft}{HTML}{E7F5F2}

\definecolor{tmFinal}{HTML}{9A3412}
\definecolor{tmFinalSoft}{HTML}{FFF1E8}

\definecolor{tmSymbolZero}{HTML}{E85D5D}
\definecolor{tmSymbolOne}{HTML}{56A86A}
\definecolor{tmSymbolTwo}{HTML}{4F7FD6}
\definecolor{tmSymbolThree}{HTML}{B35AC5}

\tikzset{
    tm arrow/.style={
        -{Stealth[length=2.2mm,width=1.6mm]},
        draw=tmMuted,
        line width=0.75pt
    },
    tm key arrow/.style={
        -{Stealth[length=2.2mm,width=1.6mm]},
        draw=tmKey,
        line width=0.85pt
    },
    tm step/.style={
        font=\scriptsize\sffamily\bfseries,
        text=tmMuted,
        fill=white,
        inner sep=1pt
    },
    tm key step/.style={
        font=\scriptsize\sffamily\bfseries,
        text=tmKey,
        fill=white,
        inner sep=1pt
    },
    tm action/.style={
        font=\tiny\sffamily,
        text=tmMuted,
        fill=white,
        inner sep=1pt
    }
}

\newcommand{\TMCard}[9]{%
    \begin{scope}[shift={(#2,#3)}]

        \path[
            fill=tmInk,
            opacity=0.07,
            rounded corners=2mm
        ]
        (-1.70,-1.77) rectangle (1.80,1.67);

        \path[
            fill=white,
            draw=tmLine,
            line width=0.55pt,
            rounded corners=2mm
        ]
        (-1.75,-1.72) rectangle (1.75,1.72);

        \path[
            fill=#9,
            rounded corners=1.2mm
        ]
        (-1.52,1.27) rectangle (1.52,1.59);

        \node[
            font=\scriptsize\sffamily\bfseries,
            text=#8
        ] at (0,1.43) {#4};

        \def\TMCell{0.36}
        \def\TMGridX{-0.90}
        \def\TMGridY{1.05}

        \foreach \sym [count=\idx from 0] in {#5} {

            \pgfmathtruncatemacro{\rr}{int(\idx/5)}
            \pgfmathtruncatemacro{\cc}{mod(\idx,5)}

            \pgfmathsetmacro{\xx}
                {\TMGridX+\cc*\TMCell}
            \pgfmathsetmacro{\yy}
                {\TMGridY-\rr*\TMCell}

            \ifcase\sym
                \def\TMCellColor{tmSymbolZero}
            \or
                \def\TMCellColor{tmSymbolOne}
            \or
                \def\TMCellColor{tmSymbolTwo}
            \or
                \def\TMCellColor{tmSymbolThree}
            \fi

            \path[
                fill=\TMCellColor,
                draw=tmGrid,
                line width=0.45pt
            ]
            (\xx,\yy)
            rectangle ++(\TMCell,-\TMCell);

            \node[
                font=\scriptsize\sffamily\bfseries,
                text=white
            ]
            at
            (\xx+0.5*\TMCell,
             \yy-0.5*\TMCell)
            {\sym};
        }

        \foreach \hr/\hc/\hs in {#6} {

            \pgfmathsetmacro{\hx}
                {\TMGridX+\hc*\TMCell}
            \pgfmathsetmacro{\hy}
                {\TMGridY-\hr*\TMCell}

            \draw[
                draw=tmInk,
                line width=1.25pt,
                rounded corners=0.7mm
            ]
            (\hx+0.025,\hy-0.025)
            rectangle
            ++(\TMCell-0.05,-\TMCell+0.05);

            \node[
                font=\tiny\sffamily\bfseries,
                text=tmInk
            ]
            at (0,-1.02)
            {Head $(\hr,\hc)$ \(\cdot\) State \hs};
        }

        \node[
            font=\tiny\sffamily,
            text=tmMuted
        ]
        at (0,-1.38)
        {#7};

        \coordinate (#1-west)  at (-1.75, 0.10);
        \coordinate (#1-east)  at ( 1.75, 0.10);
        \coordinate (#1-north) at ( 0,    1.72);
        \coordinate (#1-south) at ( 0,   -1.72);

    \end{scope}
}

\usepackage[hyphens]{url}  
\usepackage{graphicx} 
\usepackage{booktabs}
\usepackage{tabularx}
\usepackage{amsmath}
\usepackage{array}
\usepackage{placeins}
\newcolumntype{L}{>{\raggedright\arraybackslash}X}

\usepackage[most]{tcolorbox}

\definecolor{CWPromptBlue}{HTML}{245F78}
\definecolor{CWPromptBackground}{HTML}{F5F8FA}
\definecolor{CWPromptBorder}{HTML}{C7D4DC}

\newcommand{\promptitem}[1]{%
  \noindent\textbf{\color{CWPromptBlue}#1}\hspace{0.25em}%
}

\usepackage{natbib}  
\usepackage{caption} 
\usepackage{algorithm}
\usepackage{algorithmic}

\usepackage{newfloat}
\usepackage{listings}
\DeclareCaptionStyle{ruled}{labelfont=normalfont,labelsep=colon,strut=off} 
\floatstyle{ruled}
\newfloat{listing}{tb}{lst}{}
\floatname{listing}{Listing}

\title{CodeWeave: Code-Driven Data Synthesis for Interleaved Reasoning in Unified Multimodal Models}

\author{
  Jing Jin\textsuperscript{\rm 1,2}
    \thanks{Equal contribution.},
  Chenyang Ding\textsuperscript{\rm 3}
    \footnotemark[1],
  Yan Bai\textsuperscript{\rm 2}
    \footnotemark[1],
  Jun Zhuang\textsuperscript{\rm 3}
    \footnotemark[1],
  Zihan Su\textsuperscript{\rm 3},
  Weichu Xie\textsuperscript{\rm 4},
  Ziron Chen\textsuperscript{\rm 1},
  Xuanyu Zhu\textsuperscript{\rm 2,4},
  Yuying Li\textsuperscript{\rm 1},
  Hangjie Yuan\textsuperscript{\rm 5},
  Tao Feng\textsuperscript{\rm 1}
    \thanks{Corresponding author.},
  Jin Jiang\textsuperscript{\rm 4}
    \footnotemark[2]\thanks{Project leader.}
}

\affiliations{
  \textsuperscript{\rm 1}Tsinghua University\\
  \textsuperscript{\rm 2}Meituan Inc\\
  \textsuperscript{\rm 3}Central South University\\
  \textsuperscript{\rm 4}Peking University \quad
  \textsuperscript{\rm 5}Zhejiang University\\
  jin-j26@mails.tsinghua.edu.cn, chenyangding@csu.edu.cn, jinjiang@stu.pku.edu.cn
}

\begin{document}

\maketitle
\begin{figure*}[t]
    \centering
    \includegraphics[width=\textwidth]{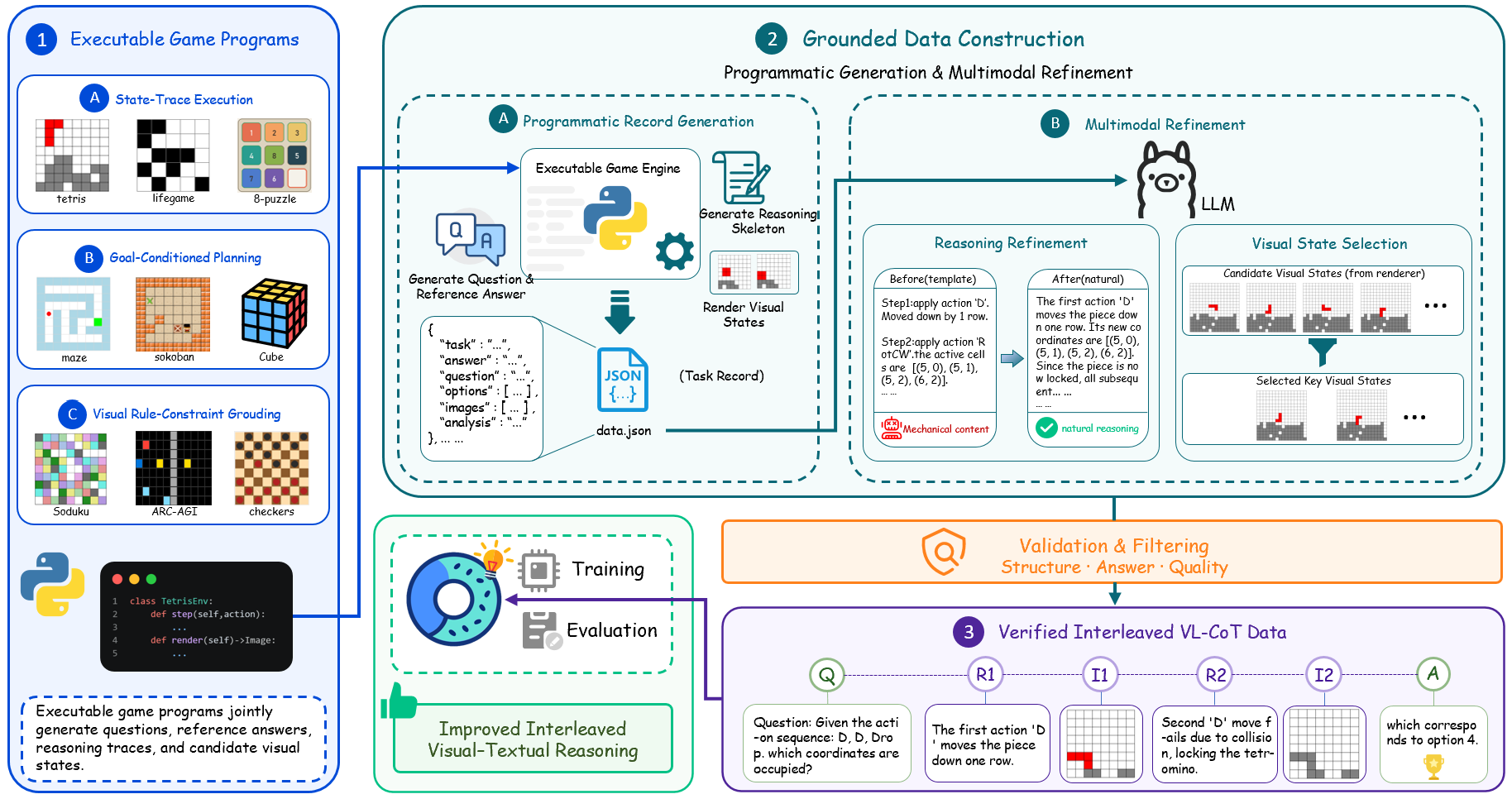}
    \caption{Overview of the CodeWeave data construction pipeline. \textbf{(1) Executable game programs} cover three reasoning families and jointly generate questions, reference answers, reasoning traces, and candidate visual states. \textbf{(2) Grounded data construction} first produces structured task records through executable game engines, and then uses a multimodal LLM to refine the reasoning text and select key visual states. The resulting records are validated and filtered for structural, answer, and quality consistency. \textbf{(3) Verified interleaved VL-CoT data} serialize reasoning text and selected visual states into training sequences. Model evaluation is conducted separately on the independently generated CodeWeave-Bench.}
    \label{fig:framework}
\end{figure*}

\begin{abstract}
High-quality supervision for interleaved vision--language reasoning remains scarce because textual reasoning, intermediate visual states, and final answers must remain grounded in the same task semantics. We present CodeWeave, a code-driven framework that constructs such supervision from executable game environments. Game-specific generators instantiate tasks, derive reference answers and raw reasoning records, and render candidate visual states. A multimodal LLM then jointly restructures the analysis and selects image references from the candidate inventory, followed by structural and heuristic filtering. Using this pipeline, we build 81,808 refined training instances from 16 game environments and CodeWeave-Bench, a 1,760-question benchmark spanning 23 games, including seven environments held out from CodeWeave fine-tuning. The collection covers state-trace execution, goal-conditioned planning, and visual rule-constraint grounding. Experiments with a unified multimodal model show substantial gains on both in-domain and held-out games, while category-level results reveal that the benefit of intermediate images depends on the dominant reasoning bottleneck.
\end{abstract}

\section{Introduction}

  Unified multimodal models are dissolving the boundary between visual understanding and visual generation. Models such as BAGEL, Janus-Pro, LongCat-Next, and
  Show-o2 integrate both capabilities within a shared framework~\citep{deng2025bagel,chen2025januspro,longcat2026next}, while MVoT and Omni-R1
  further embed visual states into the reasoning process, enabling inference to alternate across modalities~\citep{li2025mvot,cheng2026omnir1}. This
  "think-and-sketch" capability mirrors the visual thought process humans employ when solving spatial navigation, puzzle assembly, and other complex problems,
  opening a new paradigm for multimodal reasoning. ThinkMorph further demonstrates that when text and images serve as complementary modalities that jointly advance
   reasoning, unified models can obtain substantial gains on visually intensive tasks~\citep{gu2026thinkmorph}. However, training such capabilities relies on large
   quantities of high-quality interleaved reasoning data, which remains severely scarce.

  The core difficulty in constructing interleaved reasoning data lies in step-level coupling: a high-quality instance requires that the rendered image reflect the
  task state at that step, while the textual reasoning references or explains that visual state. Existing data sources each have limitations. Web-scale interleaved
   corpora offer broad coverage but cannot control the reasoning state behind each step, and collection itself is prohibitively expensive. LLM-generated
  supervision is fluent in language yet offers no guarantee that intermediate images carry reasoning-relevant information. Template-based synthetic data provides
  strong controllability but produces mechanistic reasoning traces that fail to form coherent training signals. These efforts either target the correctness of the
  final answer or merely alternate images and text, lacking a shared semantic source that simultaneously determines the prompt, visual states, reasoning
  trajectory, and target answer.

  We observe that executable task programs naturally satisfy this requirement. A parametric game environment defines a state space, transition rules, termination
  conditions, and evaluation mechanisms; coupled with a solver and a renderer, it can produce the task prompt, candidate visual states, a structured reasoning
  skeleton, and the correct answer from the same executable semantics. Prior work has explored visualized reasoning in Maze and FrozenLake~\citep{li2025mvot} and
  code-driven synthesis of verifiable game reasoning data, including Sokoban~\citep{tong2026gamerl}. Yet these works either construct interleaved traces in only a
  few environments or focus primarily on final-answer supervision, leaving the systematic construction of step-aligned interleaved game reasoning underexplored.

  Building on this, we propose CodeWeave, a code-driven framework for constructing interleaved reasoning data. CodeWeave first uses game-specific programs,
  solvers, and renderers to instantiate tasks, producing raw analyses, candidate visual states, and solver-derived answers. A multimodal LLM then restructures the
  mechanistic analysis and selects a compact subset of existing image references while preserving the underlying task record. Finally, lightweight structural and
  heuristic checks remove malformed or unreliable refinements. This design separates programmatic task construction from multimodal presentation refinement,
  producing natural interleaved supervision without requiring text and images to alternate one-to-one.

  Using CodeWeave, we construct 81,808 refined training instances from 16 in-domain game environments and a 1,760-question benchmark spanning 23 games,
  CodeWeave-Bench, with seven environments held out for out-of-domain evaluation. The collection covers state-trace execution, goal-conditioned planning, and
  visual rule-constraint grounding. Experiments reveal several important findings. Training solely on the refined CodeWeave data yields an in-domain accuracy of
  61.57\%, a 27.80-point improvement over the baseline and the highest among all configurations. Mixing with non-game interleaved data (we adopt the Zebra-CoT dataset) raises the out-of-domain accuracy to 52.45\%,
  narrowing the in-domain/out-of-domain gap from 10.97 to 3.99. On state-trace execution tasks, text-only chain-of-thought performs best, whereas on planning and
  rule-constraint tasks, interleaved reasoning holds a clear advantage, indicating that the value of intermediate images is highly dependent on the type of
  reasoning bottleneck. Training dynamics further show that out-of-domain performance peaks around 6k steps and gradually declines, while in-domain accuracy
  continues to improve up to 14k steps, reflecting a tradeoff between specialization and generalization.

  Our main contributions are as follows.
  \begin{itemize}

        \item We propose CodeWeave, the first code-driven framework for large-scale high-quality interleaved vision-language reasoning data. Executable game programs serve as
  a unified semantic source that jointly determines the prompt, visual states, reasoning trajectory, and answer, while a multimodal LLM refines the analysis and
  selects images, ensuring text-visual consistency.

    \item We organize interleaved reasoning tasks by a reasoning-bottleneck taxonomy (state-trace execution, goal-conditioned planning, visual rule-constraint
  grounding), and construct 81,808 refined training instances along with CodeWeave-Bench, a 1,760-question benchmark over 23 games with a seven-game held-out
  split.

    \item CodeWeave reaches 58.23\% Overall on CodeWeave-Bench ($+24.62$) and $+9.26$ on ChartQA. We further find that intermediate images are not uniformly
  beneficial and their value depends on the reasoning bottleneck, offering guidance for future data and model design.

  \end{itemize}

\section{Related Work}

\subsection{Interleaved Vision--Language Reasoning}
Mixed image--text modeling provides the foundation for reasoning over interleaved multimodal sequences. Flamingo demonstrates few-shot adaptation from interleaved streams, while unified architectures such as Chameleon and Show-o2 support vision and language within shared generative frameworks \citep{alayrac2022flamingo,chameleon2024,xie2025showo2}. Web-scale corpora such as MMC4, OBELICS, and MINT-1T provide broad multimodal coverage but do not explicitly constrain each image--text pair to a shared reasoning state \citep{zhu2023mmc4,laurencon2023obelics,mint1t2024}. Visual chain-of-thought methods introduce selected regions, executable visual operations, or generated visualizations as intermediate states \citep{gao2025icot,qi2026evic,li2025mvot,cheng2026omnir1}. Visual Sketchpad, MathCanvas, and Thinking with Generated Images explore auxiliary drawing, diagram generation, and visual subgoals \citep{hu2024visualsketchpad,shi2025mathcanvas,chern2025thinkinggeneratedimages}. Zebra-CoT aggregates interleaved trajectories through task-specific pipelines \citep{li2025zebracot}, whereas CodeWeave provides a unified executable framework for scalable construction of program-grounded trajectories with aligned reasoning, visual states, and answers. Related benchmarks analyze when visual thoughts help or hurt, while post-training methods optimize interleaved outputs \citep{guo2025rbenchv,zhou2026mira,jin2026looklight,nie2025unifiedgrpo,liu2026dualbottlenecks}.

\subsection{Programmatic and Verifiable Data Synthesis}
Programmatic generation provides semantic control and verifiable supervision for visual reasoning. CLEVR constructs compositional questions from structured scenes; RAVEN, PGM, and ARC emphasize relational structure, rule induction, and controlled generalization; and CLEVRER extends programmatic reasoning to temporal and causal events \citep{johnson2017clevr,zhang2019raven,barrett2018pgm,chollet2019measure,yi2020clevrer}. Games are particularly suitable because their states, transitions, goals, and legality conditions are executable. Game-RL similarly synthesizes verifiable game reasoning data \citep{tong2026gamerl}, but primarily as VQA-style supervision with visual inputs and textual reasoning. CodeWeave instead constructs step-aligned interleaved trajectories whose intermediate renderings directly support individual reasoning steps. The prompt, reasoning skeleton, candidate renderings, and answer originate from the same executable task record, while multimodal refinement improves presentation without altering its semantics.

\section{CodeWeave Framework}
\label{sec:method}

\subsection{Overview}

CodeWeave converts executable game tasks into interleaved vision--language supervision in two stages (Figure~\ref{fig:framework}). A game-specific generator first produces a raw task record with a question, program-derived analysis, candidate visual observations, and solver-derived answer. A multimodal LLM then restructures the analysis while selecting a compact subset of the existing image references; the result is filtered and serialized for training.

For a game $g$, task template $t$, and sampled parameters $\theta$, the raw record is
\[
x^{\mathrm{raw}} = F_g(t,\theta)
= \bigl(q, a^{\mathrm{raw}}, \mathcal{C}, y, \mu\bigr),
\]
where $q$ is the task prompt, $a^{\mathrm{raw}}$ is the program-derived analysis, $\mathcal{C}=((h_0,I_0),\ldots,(h_M,I_M))$ is the keyed candidate-image inventory, $y$ is the reference answer, and $\mu$ stores game-specific metadata. This common representation supports heterogeneous generators whose internal procedures may encode state updates, plans and subgoals, or rule and constraint derivations.

\subsection{Programmatic Seed Construction}

We co-wrote the game programs with large language models for this work and manually checked the rules and code. Each game uses a task-specific simulator, solver, or generator to instantiate the question, derive the reference answer, and render candidate states from the same executable instance. State-execution tasks record the effects of specified operations; planning tasks retain an answer-relevant derivation from search; and rule-constraint tasks record legality decisions, candidate elimination, or constraint updates. The record preserves the evidence needed to justify the answer rather than the solver's complete internal computation. Candidate images depict relevant states, subgoals, configurations, or updated constraints, but the accompanying program logs can be fragmented, repetitive, and visually over-complete.

\subsection{Multimodal Refinement and Filtering}

Each image key identifies a rendering of the program state at the corresponding step. We require Qwen3.6 Plus to preserve this correspondence, the order of retained states, the key transitions, and the reference answer. Given the record and its candidate images, Qwen3.6 Plus rewrites the program-derived analysis and expresses visual-state selection through ordered references to existing image keys:
\[
\begin{array}{@{}l@{\;}c@{\;}l@{}}
a^{\mathrm{ref}} & = &
\mathcal{M}(q,a^{\mathrm{raw}},\mathcal{C},y,\mu;p),\\
K & = &
\langle k_1,\ldots,k_m\rangle
= \operatorname{Refs}(a^{\mathrm{ref}}).
\end{array}
\]
where $p$ is the refinement prompt and each $k_i$ refers to an image in $\mathcal{C}$.

\noindent\textbf{Reasoning refinement.}
On the text side, the model converts the template-like execution trace into concise, natural step-by-step reasoning. The refinement removes mechanical repetition while retaining the decisive transitions, causal dependencies, and evidence supporting the stored answer.

\noindent\textbf{Visual-state selection.}
On the visual side, the model selects an ordered set of candidate states through image placeholders in the rewritten analysis. Selection is restricted to images already stored in $\mathcal{C}$ and favors minimally sufficient visual evidence for important transitions, decisions, subgoals, or constraint updates, without imposing a fixed image budget.

\begin{tcolorbox}[
  enhanced,
  breakable,
  width=\columnwidth,
  colback=CWPromptBackground,
  colframe=CWPromptBorder,
  boxrule=0.35pt,
  borderline west={2.4pt}{0pt}{CWPromptBlue},
  arc=1.2mm,
  outer arc=1.2mm,
  boxsep=0pt,
  left=2.2mm,
  right=2.2mm,
  top=0.8mm,
  bottom=1.4mm,
  before skip=5pt,
  after skip=5pt,
  title={Abridged Multimodal Refinement Prompt},
  coltitle=CWPromptBlue,
  colbacktitle=CWPromptBackground,
  fonttitle=\small\bfseries,
  titlerule=0.35pt,
  toptitle=1.2mm,
  bottomtitle=0.9mm,
  fontupper=\footnotesize
]
\raggedright
\setlength{\parindent}{0pt}

\promptitem{Scope.}
Modify only \texttt{analysis}, return valid JSON in English, and keep all other fields unchanged. Preserve the task facts, answer, key transitions, causal links, and reasoning direction; do not re-solve the task or introduce new content.

\par\vspace{0.45em}

\promptitem{Reasoning refinement.}
Convert the program record into concise, natural, step-by-step reasoning. Merge redundant operations while retaining decisive evidence and causal progression; avoid summaries and execution logs.

\par\vspace{0.45em}

\promptitem{Visual-state selection.}
Use only image placeholders already present in the input. Retain a minimally sufficient set covering the initial state, decision-critical transitions, and the final key state. Remove redundant frames, preserve the original image order, and interleave each retained image with the reasoning it supports.
\end{tcolorbox}

\noindent\textbf{Serialization and validation.}
After refinement, all non-analysis fields are copied from the raw record, and the keys in $K$ are bound to their stored images during serialization. The resulting sequence need not alternate text and images one-to-one: multiple reasoning spans may occur between images, and an image may be referenced more than once. Post-processing rejects unparsable or empty outputs, verifies preservation of the reference answer, and filters analyses dominated by unresolved questions, excessive indecision, or repeated self-correction. We flag samples when the weighted sum of expressions of self-doubt reaches a preset threshold. We also sampled complete training and model-generated trajectories. Two annotators independently checked each image--text step for factual and state accuracy, image--text alignment, and task relevance. Pass rates exceeded 97\% on all three criteria for training trajectories and 89\% for model-generated trajectories. These results show that intermediate images generally depict the states described in the reasoning and support the reliability of the refined training data.

\section{Dataset}
\label{sec:dataset}

Of the 158,968 records generated across 23 games, 107,984 come from the 16 training games. We reserve the other 50,984 records for release and exclude them from all experiments (Table~\ref{tab:data_resources}).

\subsection{Training Corpus}

The raw training corpus contains 855,240 candidate images. Refinement and filtering retain 81,808 instances. For these same instances, image selection reduces total references from 644,276 to 335,367, the mean per instance from 7.88 to 4.10, and the median from 6 to 3.

Each instance comprises a prompt, an initial image, an interleaved analysis, and a final answer. The number and placement of images vary by trace. Board size, obstacle density, solution depth, branching factor, and constraint count govern task difficulty.

\emph{CodeWeave-Raw} retains all 107,984 original records, including program logs and candidate images, before refinement or filtering. \emph{Text-CoT} removes only intermediate image references from the refined traces. \emph{General-CoT} contains 115,580 converted Zebra-CoT instances with 571,211 images. \emph{CodeWeave + General} pools both sources (197,388 records).

\begin{table}[t]
\centering
\scriptsize
\renewcommand{\arraystretch}{1.12}
\setlength{\tabcolsep}{2.2pt}
\begin{tabularx}{\columnwidth}{
    @{}
    >{\raggedright\arraybackslash}p{0.27\columnwidth}
    >{\raggedleft\arraybackslash}p{0.14\columnwidth}
    >{\raggedleft\arraybackslash}p{0.17\columnwidth}
    >{\raggedright\arraybackslash}X
    @{}
}
\toprule
\textbf{Dataset} & \textbf{Samples} & \textbf{Images} & \textbf{Usage} \\
\midrule
CodeWeave-Raw
& 107,984
& 855,240
& Training (Game-Raw) \\
CodeWeave-Refined
& 81,808
& 335,367
& Training (Game-Only / Text-Only / Mixed) \\
Zebra-CoT (Converted)
& 115,580
& 571,211
& Training (Zebra-Only / Mixed) \\
Held-out Game Records
& 50,984
& 209,034
& Release only; not used in experiments \\
\bottomrule
\end{tabularx}
\caption{Summary of the data resources. The refined corpus is derived from the raw corpus,
and the held-out records are not used in the reported experiments.}
\label{tab:data_resources}
\end{table}

\subsection{CodeWeave-Bench}

CodeWeave-Bench comprises 1,760 independently generated questions across all 23 games. Each has 2 to 17 options and exactly one correct answer. Given only the prompt and initial image, the model generates its reasoning, optionally including intermediate images, and selects an answer.

\begin{figure*}[t]
    \centering
    \includegraphics[width=0.98\textwidth]{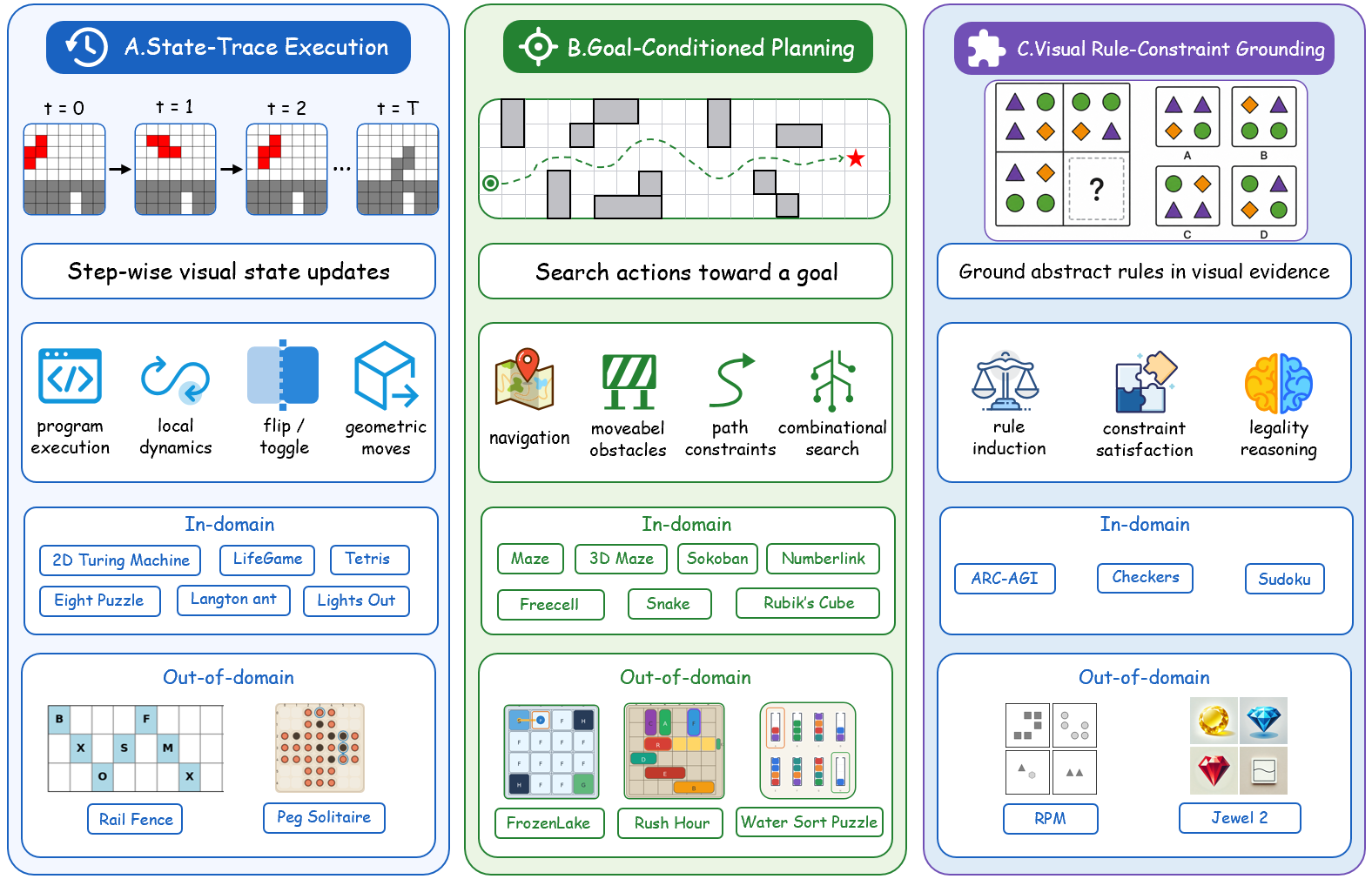}
    \caption{Reasoning taxonomy and game-level domain split in CodeWeave. From left to right, \textbf{(1) State-Trace Execution} requires step-wise visual-state updates, \textbf{(2) Goal-Conditioned Planning} requires searching for actions toward a target state, and \textbf{(3) Visual Rule-Constraint Grounding} requires inferring and applying rules from visual evidence. Each family contains in-domain games used for training and out-of-domain games held out from training and evaluated with independently generated CodeWeave-Bench questions.}
    \label{fig:game_taxonomy}
\end{figure*}

\textbf{Game taxonomy for interleaved multimodal reasoning.}
We group games by the dominant reasoning demand of the generated tasks (Figure~\ref{fig:game_taxonomy}). A game can involve several skills. Rubik's Cube combines state tracking with search, and Lights Out combines local simulation with finite-horizon planning.

\emph{State-Trace Execution} requires the model to apply given rules or operations while maintaining a temporally consistent sequence of visual states. These tasks emphasize faithful state updates and expose errors such as state forgetting, position drift, skipped transitions, or invalid updates.

\emph{Goal-Conditioned Planning} requires reasoning from a current visual state toward a specified goal. The model must search for feasible paths, select or compare actions, identify intermediate subgoals, and respect obstacles, reachability conditions, or other visual constraints.

\emph{Visual Rule-Constraint Grounding} requires applying abstract rules or structural constraints to local visual evidence to infer relations, rule out candidates, or justify a decision.

\begin{figure}[t]
\centering
\includegraphics[width=\linewidth]{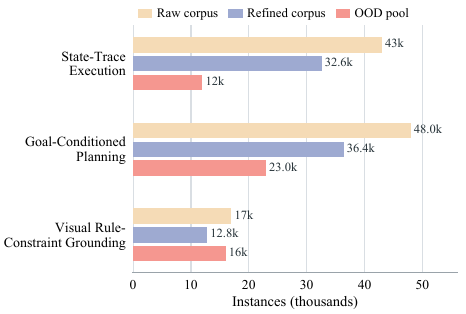}
\caption{Composition of the raw and refined in-domain training corpora and
the generated held-out records across the three reasoning families. The
held-out records are released but excluded from the reported experiments.}
\label{fig:dataset_overview}
\end{figure}

Figure~\ref{fig:dataset_overview} shows the distribution of records by family. In the order above, the families contain 6, 7, and 3 ID games and 2, 3, and 2 OOD games.

\textbf{Domain split and evaluation.}
ID evaluation uses the same 16 games and templates as training. We independently sample seeds and configurations to generate fresh initial states, renderings, and answers without reusing training instances.

\begin{table}[!t]
\centering
\scriptsize
\renewcommand{\arraystretch}{1.08}
\setlength{\tabcolsep}{2.8pt}
\begin{tabularx}{\columnwidth}{@{}lLrc@{}}
\toprule
Setting & Training data & Steps & Loss \\
\midrule
Base Model & No fine-tuning & -- & -- \\
CodeWeave & Refined game data & 8k & CE+MSE \\
CodeWeave + General & Game + Zebra-CoT (50/50) & 8k & CE+MSE \\
General-CoT & Converted Zebra-CoT & 8k & CE+MSE \\
Text-CoT & Refined data; reasoning images removed & 8k & CE \\
CodeWeave-Raw & All 107,984 ID records before refinement & 8k  & CE+MSE \\
\bottomrule
\end{tabularx}
\caption{Training configurations. All settings retain the initial visual observation; CE+MSE settings additionally supervise intermediate image generation.}
\label{tab:configs}
\end{table}

We fixed the seven OOD games before fine-tuning and excluded them from both CodeWeave and General-CoT. This split tests transfer to new game mechanics that share reasoning primitives with the training games. It places no restrictions on pretraining data.

We select checkpoints and compare models using final-answer accuracy against program-derived references. We average accuracies equally across 23 games for Overall, 16 for ID, and seven for OOD.

\section{Experiments}
\label{sec:experiments}

\subsection{Experimental Setup}



\textbf{Model and training.}
Our main experiments use BAGEL-7B-MoT, comprising a Qwen2-7B language model, a SigLIP vision encoder, and a Flux VAE. We fine-tune all BAGEL parameters without LoRA adapters. We first used the ID and OOD splits of CodeWeave-Bench to compare training durations and mixing ratios. We then fixed the training duration at 8k steps for the main comparisons in Table~\ref{tab:configs} and sampled the two sources equally (1:1) in CodeWeave + General. Text tokens are optimized with cross-entropy (CE), while interleaved settings additionally use an image reconstruction objective (MSE). We use AdamW with a learning rate decayed from $2\times10^{-5}$ to $10^{-6}$, 100 warmup steps, bfloat16 precision, FSDP hybrid sharding, activation checkpointing, and a 50k-token batch budget. Examples are capped at 15 images; checkpoints are saved every 1,000 steps. Training uses eight NVIDIA H200 GPUs.

\textbf{Inference and evaluation.}
Every setting receives the task prompt and initial visual observation. Interleaved settings may generate a $512\times512$ intermediate image, encode it back into context, and continue reasoning; Text-CoT proceeds with text-only reasoning after the initial image. We allow at most 15 interleaved rounds and 4,000 text tokens per round, and report game-level macro accuracy on the 1,760-question CodeWeave-Bench.

\subsection{Main Results}


Table~\ref{tab:main} reports final-answer accuracy on CodeWeave-Bench. CodeWeave obtains the best Overall score, 58.23\%, improving over the base model by 24.62 points, and reaches the strongest In-Domain result at 61.57\%. CodeWeave + General yields the best OOD accuracy at 52.45\%, 1.85 points above CodeWeave, while narrowing the In-Domain--OOD gap from 10.97 to 3.99 points. These results show that refined game supervision is strongest on environments aligned with training, whereas adding general interleaved data improves transfer to held-out mechanics. Table~\ref{tab:category} further breaks down performance by reasoning family and domain split.

\begin{table}[!t]
\centering
\footnotesize
\renewcommand{\arraystretch}{1.08}
\setlength{\tabcolsep}{3.2pt}
\resizebox{\columnwidth}{!}{%
\begin{tabular}{@{}lccc@{}}
\toprule
Setting & Overall (23) & In-Domain (16) & OOD (7) \\
\midrule
Base Model & 33.61 & 33.77 & 33.24 \\
CodeWeave-Raw & 47.45 & 46.53 & 49.57 \\
Raw-retained & 51.48 & 52.38 & 49.43 \\
General-CoT & 38.45 & 34.49 & 47.51 \\
Text-CoT & 55.14 & 59.07 & 46.13 \\
CodeWeave + General & 55.23 & 56.44 & \textbf{52.45} \\
\textbf{CodeWeave} & \textbf{58.23} & \textbf{61.57} & 50.60 \\
\bottomrule
\end{tabular}%
}
\caption{Final-answer accuracy (\%) on CodeWeave-Bench. Text-CoT retains the initial visual observation but uses text-only reasoning thereafter.}
\label{tab:main}
\end{table}



\begin{table*}[t]
\centering
\footnotesize
\renewcommand{\arraystretch}{1.08}
\setlength{\tabcolsep}{5pt}
\begin{tabular*}{\textwidth}{@{\extracolsep{\fill}}llcccccc@{}}
\toprule
Family & Split & Base & CodeWeave & +General & Gen-CoT & Text-CoT & CodeWeave-Raw \\
\midrule
A. State-Trace & ID & 34.29 & 51.04 & 46.10 & 37.15 & \textbf{59.22} & 48.30 \\
Execution & OOD & 34.43 & 49.14 & \textbf{52.14} & 48.72 & 46.86 & 51.43 \\
\midrule
B. Goal-Conditioned & ID & 34.11 & \textbf{66.15} & 61.94 & 35.68 & 58.94 & 47.88 \\
Planning & OOD & 39.82 & 61.96 & \textbf{63.39} & 51.61 & 56.07 & 58.81 \\
\midrule
C. Rule-Constraint & ID & 31.94 & \textbf{71.94} & 64.31 & 26.39 & 59.08 & 39.84 \\
Grounding & OOD & 22.16 & 35.00 & 36.33 & \textbf{40.17} & 30.50 & 33.84 \\
\bottomrule
\end{tabular*}
\caption{Per-family accuracy (\%) on CodeWeave-Bench. Families are defined by the dominant reasoning bottleneck. Bold indicates the best result in each row.}
\label{tab:category}
\end{table*}


\begin{table*}[t]
\centering
\footnotesize
\renewcommand{\arraystretch}{1.08}
\setlength{\tabcolsep}{4pt} 
\begin{tabular*}{\textwidth}{@{\extracolsep{\fill}}lcccccc@{}} 
\toprule
Benchmark & Base & CodeWeave & +General & Gen-CoT & Text-CoT & CodeWeave-Raw \\
\midrule
MMMU (Dev/Val) \citep{yue2024mmmu} & 50.89 & 52.33 & \textbf{55.79} & 53.67 & 54.00 & 50.82 \\
MMMU-Pro (10c) \citep{yue2024mmmupro} & 37.75 & 38.59 & 39.08 & \textbf{40.12} & 36.65 & 37.26 \\
HallusionBench \citep{guan2023hallusionbench} & 68.03 & 68.09 & \textbf{68.56} & 67.19 & 65.72 & 66.01 \\
ChartQA (Test) \citep{masry2022chartqa} & 61.82 & \textbf{71.08} & 63.48 & 66.64 & 62.68 & 64.33 \\
MathVista (MINI) \citep{lu2024mathvista} & \textbf{72.60} & 69.50 & 70.30 & 70.60 & 67.40 & 67.57 \\
VisWorld$^\dagger$ \citep{wu2026visual} & 16.60 & 20.20 & \textbf{22.83} & 17.40 & 15.70 & 18.14 \\
\bottomrule
\end{tabular*}
\caption{Accuracy (\%) on general visual-reasoning benchmarks. All settings use interleaved inference except Text-CoT. $\dagger$ denotes a partial evaluation.}
\label{tab:general}
\end{table*}

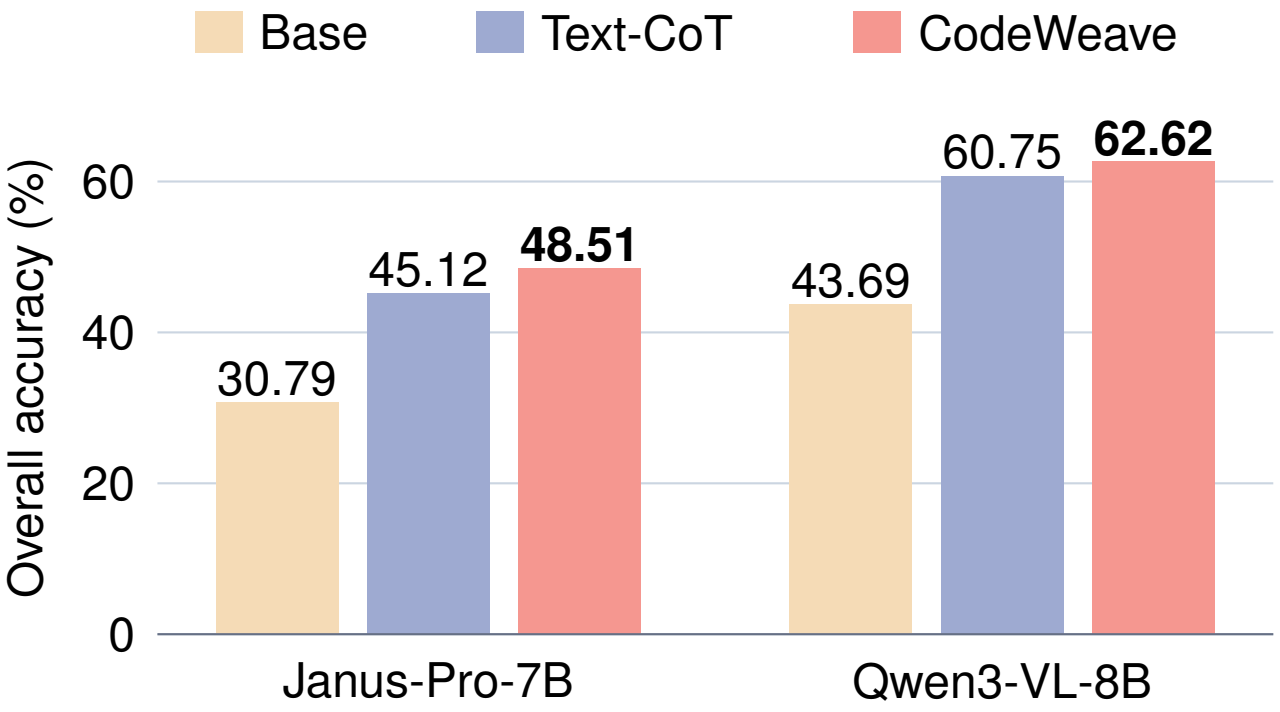
\begin{figure}[!b]
    \centering
    \captionsetup{strut=false}
    \definecolor{cwBase}{HTML}{F5DBB6}
    \definecolor{cwTextCoT}{HTML}{9EAAD1}
    \definecolor{cwInterleaved}{HTML}{F59790}
    \begin{tikzpicture}[x=1pt,y=1.42pt,font=\sffamily\footnotesize,
                        every node/.style={text=black,inner sep=1pt}]
        \foreach \tick in {0,20,40,60}{
            \draw[tmLine,thin] (0,\tick) -- (210,\tick);
            \node[anchor=east] at (-3,\tick) {\tick};
        }
        \node[rotate=90] at (-24,34) {Overall accuracy (\%)};
        \foreach \x/\shade/\method in {7/cwBase/Base,60/cwTextCoT/Text-CoT,131/cwInterleaved/CodeWeave}{
            \fill[\shade] (\x,77) rectangle ++(9,5.5);
            \node[anchor=west] at (\x+11,79.75) {\method};
        }
        \foreach \center/\model/\base/\cot/\cw in {
            51/Janus-Pro-7B/30.79/45.12/48.51,
            159/Qwen3-VL-8B/43.69/60.75/62.62}{
            \node[anchor=north] at (\center,-3) {\model};
            \fill[cwBase] (\center-40,0) rectangle (\center-17,\base);
            \fill[cwTextCoT] (\center-11.5,0) rectangle (\center+11.5,\cot);
            \fill[cwInterleaved] (\center+17,0) rectangle (\center+40,\cw);
            \node[anchor=south] at (\center-28.5,\base) {\base};
            \node[anchor=south] at (\center,\cot) {\cot};
            \node[anchor=south,font=\sffamily\footnotesize\bfseries] at (\center+28.5,\cw) {\cw};
        }
        \draw[tmMuted,thin] (0,0) -- (210,0);
    \end{tikzpicture}
    \caption{CodeWeave improves Overall accuracy over Text-CoT on both models evaluated on CodeWeave-Bench. Base denotes the initial model.}
    \label{fig:cross-model}
\end{figure}

\textbf{Transfer across models.} To test whether the benefits of CodeWeave extend beyond BAGEL, we fine-tuned Janus-Pro-7B and Qwen3-VL-8B on either text-only reasoning traces or trajectories interleaving text and intermediate visual states. Compared with Text-CoT, CodeWeave improved Overall accuracy by 3.39 points on Janus-Pro-7B and 1.87 points on Qwen3-VL-8B (Figure~\ref{fig:cross-model}). Qwen3-VL-8B generated only text at inference in both settings. Its gain shows that visual states in the training trajectories can help a VLM reason even when it produces no intermediate images at inference.

\subsection{Generalization to General VLM Benchmarks}

To examine transfer beyond games, we evaluate on six general visual-reasoning benchmarks (Table~\ref{tab:general}). CodeWeave + General performs best on MMMU, HallusionBench, and VisWorld, while CodeWeave yields the largest gain on ChartQA ($+9.26$). General-CoT leads MMMU-Pro, and the Base Model remains strongest on MathVista. The mixed settings partially mitigate the MathVista regression, showing that game-derived supervision can improve structured visual reasoning while broader interleaved data helps preserve general capabilities.

\begin{figure}[!t]
    \centering
    \includegraphics[width=\columnwidth]{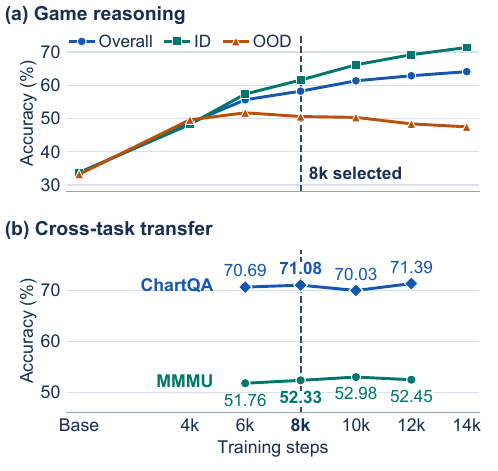}
    \caption{The 8k checkpoint (dashed line) balances game accuracy and transfer. (a) CodeWeave-Bench accuracy during CodeWeave-only fine-tuning, starting from the base model. (b) Accuracy on MMMU (Dev/Val) and ChartQA (Test) at the four checkpoints evaluated on both tasks.}
    \label{fig:codeweave-training-dynamics}
\end{figure}

\subsection{Analysis and Ablations}

\noindent\textbf{Intermediate images.}
At the same 8k checkpoint, disabling intermediate image generation and adapting the prompt for text yielded 45.71\% Overall, 49.33\% ID, and 37.43\% OOD. Allowing the model to generate images and use them in subsequent steps raised accuracy to 58.23\%, 61.57\%, and 50.60\%, respectively. The 12.52-point Overall gain supports the contribution of intermediate images to reasoning. Table~\ref{tab:category} shows where interleaving helps most. On ID games, CodeWeave exceeds Text-CoT by 7.21 points on planning and 12.86 on rule grounding, where images can represent subgoals and spatial relations. Text-CoT leads by 8.18 points on state execution, where coordinates or small matrices can express deterministic updates.

\medskip
\noindent\textbf{Trajectory refinement.}
Table~\ref{tab:main} separates sample retention from trajectory refinement. Training on the original trajectories for just the 81,808 retained instances (Raw-retained) raises Overall accuracy from 47.45\% to 51.48\%. With these instances and training settings fixed, rewriting the reasoning and selecting images together yield a further 6.75 points Overall, 9.19 on ID, and 1.17 on OOD. Relative to the full raw corpus, the largest ID gains are on rule grounding ($+32.10$) and planning ($+18.27$). Refined training also improves all six external scores over raw training, with the largest gain on ChartQA ($+6.75$).

\medskip
\noindent\textbf{Training dynamics.}
The model needs sufficient training to learn when to generate visual states and how to reason from them. As training continues, ID accuracy rises while OOD accuracy peaks at 6k and then declines (Figure~\ref{fig:codeweave-training-dynamics}a). From 6k to 8k, ID accuracy rises from 57.37\% to 61.57\%, while OOD accuracy falls only 1.13 points to 50.60\%. We chose 8k for the main comparisons to balance these gains on familiar games with transfer to held-out games.

External evaluation supports this choice (Figure~\ref{fig:codeweave-training-dynamics}b). At 8k, accuracy is within 0.65 points of the best observed score on MMMU and 0.31 points on ChartQA. All four checkpoints from 6k to 12k outperform the base model on both tasks (Table~\ref{tab:general}), indicating that the transfer gains persist across training durations.

\begin{figure}[t]
    \centering
    \includegraphics[width=0.95\linewidth]{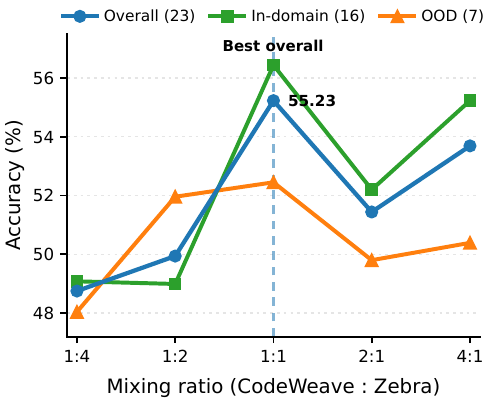}
    \caption{Top-level performance across CodeWeave:Zebra mixing ratios. The 1:1 setting achieves the best Overall result.}
    \label{fig:mixed-top-level}
\end{figure}

\medskip
\noindent\textbf{Data mixture.}
Of the five sampling ratios we tested, a 1:1 mixture of CodeWeave and General-CoT yielded the highest accuracy on both in-domain and held-out games (Figure~\ref{fig:mixed-top-level}). We used this ratio for the main mixed-data comparison.





\section{Conclusion}

We presented CodeWeave, a framework that constructs step-aligned interleaved vision-language reasoning data from executable games by
separating program-grounded semantic construction from multimodal
language refinement. CodeWeave yields 81,808 training instances and
CodeWeave-Bench, covering 23 games with ID and OOD splits. Models
trained on refined data reach 58.23\% Overall accuracy ($+24.62$), with the largest gains on goal-conditioned planning and rule-constraint grounding. Mixing CodeWeave with general interleaved data further improves OOD accuracy to 52.45\% and reduces the ID--OOD gap to 3.99 points. Intermediate visual states are most beneficial for planning and constraint reasoning, while text-only traces remain competitive for deterministic state execution. The gains also transfer to general VLM benchmarks, and checkpoint analysis reveals a specialization--generalization tradeoff.

\nocite{jin2026unveiling,chen2026snapbench,xie2026step}
\bibliography{aaai2027}

\end{document}